\documentclass[sigconf]{aamas}

\usepackage{balance}
\usepackage{amsmath,mathtools,bm}
\usepackage{graphicx}
\usepackage{booktabs,multirow,array}
\usepackage{enumitem}
\usepackage{microtype}
\usepackage{tikz}
\usetikzlibrary{positioning,arrows.meta}
\usepackage{pgfplots}
\pgfplotsset{compat=1.18}

\makeatletter
\gdef\@copyrightpermission{
  \begin{minipage}{0.2\columnwidth}
   \href{https://creativecommons.org/licenses/by/4.0/}{\includegraphics[width=0.90\textwidth]{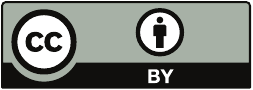}}
  \end{minipage}\hfill
  \begin{minipage}{0.8\columnwidth}
   \href{https://creativecommons.org/licenses/by/4.0/}{This work is licensed under a Creative Commons Attribution International 4.0 License.}
  \end{minipage}
  \vspace{5pt}
}
\makeatother
\setcopyright{ifaamas}
\acmConference[AAMAS 2027]{Proc.\@ of the 26th International Conference
on Autonomous Agents and Multiagent Systems (AAMAS 2027)}{3--7 May 2027}{Hanoi, Vietnam}{M.~Baldoni, F.~Fang, W.~Yeoh, N.~Yorke-Smith (eds.)}
\copyrightyear{2027}
\acmYear{2027}
\acmDOI{}
\acmISBN{}
\submissionType{Research Paper Track}

\newcommand{\Exp}{\mathrm{Exp}}

\DeclareMathOperator{\Log}{Log}
\providecommand{\clip}{\operatorname{clip}}

\definecolor{gaincolor}{RGB}{0,0,0}
\definecolor{dropcolor}{RGB}{180,45,45}
\newcommand{\gain}[1]{%
  \hspace{0.15em}{\scriptsize\textcolor{gaincolor}{$\uparrow\,#1$}}%
}

\title[Training Action-Chunked Policies for Variable Replanning Horizons]{Training Action-Chunked Robot Policies for Variable Replanning Horizons}

\author{Qinglin Yang}
\authornote{Qinglin Yang and Sheng Liu contributed equally to this work.}
\affiliation{
  \institution{Friedrich-Alexander-Universit\"at Erlangen-N\"urnberg (FAU)}
  \city{Erlangen}
  \country{Germany}
}
\affiliation[obeypunctuation=true]{
  \institution{ModelBest,~}
  \country{China}
}

\author{Boxuan Zhang}
\affiliation{
  \institution{Technical University of Munich (TUM)}
  \city{Munich}
  \country{Germany}
}

\author{Sheng Liu}
\authornotemark[1]
\authornote{Corresponding author.}
\affiliation{
  \institution{Karlsruhe Institute of Technology (KIT)}
  \city{Karlsruhe}
  \country{Germany}
}
\email{liushenglsa@163.com, sheng.liu@student.kit.edu}

\begin{abstract}

Action-chunked robot policies reduce inference cost by predicting multiple future controls from a single observation, but their native training objectives generally do not explicitly evaluate the controller-space effect of the segment executed before replanning. Two considerations arise: \textbf{1) variable execution horizons}, where only an unknown prefix may be executed before replanning, and \textbf{2) locally varying command activity}, which can motivate different translation, rotation, and gripper penalties without assuming known semantic stages.
In this paper, we introduce \textsc{\textbf{CHASE}} (\textbf{C}hunk \textbf{H}orizon-\textbf{A}daptive \textbf{S}tage-weighted \textbf{E}rror), a training-only objective for action-chunked robot policies. While the native objective supervises the policy's predicted
representation, \textsc{CHASE} additionally supervises the
controller-space effect of every plausible executed prefix. Specifically, \textbf{1) Horizon-adaptive prefix risk} composes predicted and demonstrated pose commands in \(SE(3)\), evaluates translation, rotation, and gripper endpoint--occupancy discrepancies over all plausible executed prefixes, and applies a differentiable soft worst-case aggregation to emphasize high-risk horizons. \textbf{2) Reference-activity-conditioned weighting} derives horizon-specific command-group weights from a causal, recency-weighted window of demonstrated actions, without identifying semantic stages. \textbf{3) Plug-in supervision} preserves the original policy architecture, inference procedure, and native training objective, while adding no learned parameters and no inference-time cost.
Across four action-chunked policy families, CHASE improves average LIBERO-Plus success by \(2.6\)--\(2.9\) points. In a separate LIBERO-Plus Long-suite cadence study, its short-cadence gain is \(8.2\) points, of which \(6.9\) points are already obtained without reference weighting; on RoboCasa tabletop tasks, it raises average success from \(41.3\%\) to \(50.2\%\). On three real-robot tasks, \(\pi_{0.5}+\textsc{CHASE}\) improves average success from \(72.2\%\) to \(84.4\%\).
\end{abstract}

\keywords{Robotic manipulation, Action Chunk, Imitation Learning}
\ccsdesc[500]{Computing methodologies~Imitation learning}
\ccsdesc[300]{Computer systems organization~Robotics}

\begin{document}
\maketitle


\section{Introduction}

Autonomous robot policies increasingly predict an \emph{action chunk}: several future controls from one observation~\citep{zhao2023act}, which reduces how often a policy must be queried, but it also makes execution a temporal decision. A controller must choose how much of a predicted action chunk to commit before it observes again and replans. This choice arises in receding-horizon control and in systems with variable scheduling or inference delays. It changes which part of the chunk determines the robot's motion, yet most policy objectives supervise individual action coordinates or generative targets rather than the controller-space effect of an executed segment.

This paper studies the learning side of that problem. Given a predicted chunk of length \(H\), let \(e\leq H\) be the number of actions the controller executes before replanning. Even when the policy is trained on full demonstrations, performance at a shorter \(e\) depends on the errors accumulated over that prefix. For incremental Cartesian commands, the effect is geometric: a sequence of small translation and rotation errors is composed by the controller, and its resulting pose discrepancy need not equal the sum of elementwise losses. Gripper timing adds another segment-level effect. Training on the whole chunk alone can therefore obscure an inaccurate prefix that is exposed to the environment. Recent methods address chunk execution through inference-time coordination, conditioning, or action selection~\citep{black2025rtcneurips,black2025trainingtime,weng2025tas,son2025lipo,wang2026remac}. We ask a complementary question: can a policy be trained to remain accurate over candidate prefixes without changing its architecture or deployment wrapper?

\begin{figure*}[t]
\centering
\includegraphics[width=\textwidth]{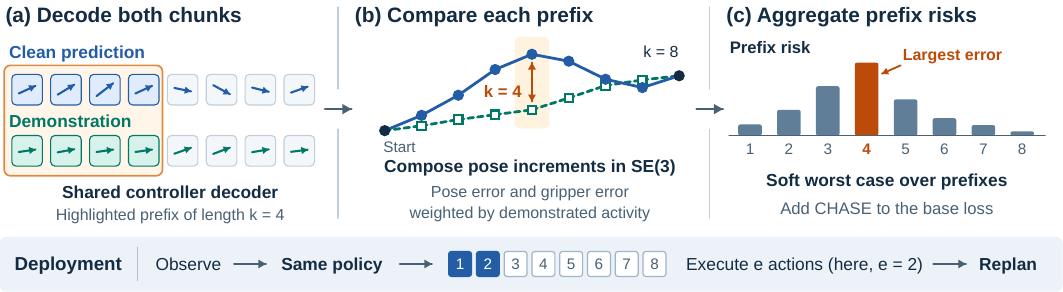}
\caption{CHASE during training and deployment. (a) A shared decoder maps predictions and demonstrations to controller commands. (b) The composed positions agree at \(k=8\) in the illustrated projection but differ at \(k=4\). (c) A soft maximum emphasizes high-risk prefixes. At deployment, the existing controller chooses \(e\) and replans as usual.}
\label{fig:overview}
\Description{The blue predicted commands and green demonstration differ at the fourth command and converge after eight. Training compares all prefixes. Deployment uses the same policy and executes two commands in this example.}
\end{figure*}

We propose \textsc{\textbf{CHASE}} (\textbf{C}hunk \textbf{H}orizon-\textbf{A}daptive \textbf{S}tage-weighted \textbf{E}rror), a training objective that decodes predicted and reference actions into controller commands, composes pose increments in \(SE(3)\), and evaluates translation, rotation, and gripper discrepancies for each candidate prefix (Figure~\ref{fig:overview}). A soft worst-case aggregation emphasizes horizons with large discrepancy. A second, supporting component uses a causal recency-weighted window of demonstrated commands to adjust group penalties at each candidate horizon; it does not estimate a semantic phase. 


We evaluate CHASE under fixed and within-episode execution-horizon schedules, and test transfer across policy families, in simulated benchmarks, and on a real robot arm. On LIBERO-Plus, CHASE improves mean success by 2.6--2.9 points across four policy families. In the separate Long-suite cadence experiment, its mean success at \(e\in\{1,2,4\}\) is 8.2 points above pointwise behavior cloning (6.9 points without reference weighting and a further 1.3 points with it). 
In summary, our contributions are:

\begin{itemize}
    \item We formulate executed-prefix fidelity for action-chunked
    policies under variable replanning horizons, introducing a
    controller-space discrepancy that captures composed \(SE(3)\)
    pose errors and gripper endpoint--occupancy behavior.

    \item We propose \textsc{CHASE}, a training-only, policy-agnostic
    objective that combines soft worst-case prefix-risk aggregation
    with reference-activity-conditioned command weighting.
    It complements native training objectives without modifying
    policy architectures or inference procedures.

    \item We validate \textsc{CHASE} across multiple policy families,
    simulation benchmarks, execution-cadence shifts, and real-robot
    tasks. Extensive ablations demonstrate the central role of
    prefix supervision and the additional benefits of
    reference-conditioned weighting.
\end{itemize}

\section{Related Works}

\paragraph{Generalist and action-sequence robot policies.}
BC-Z \citep{jang2022bcz}, RT-1 \citep{brohan2022rt1}, PaLM-E \citep{driess2023palme}, and RT-2 \citep{
zitkovich2023rt2} advanced language-conditioned and multimodal robot learning, while Open X-Embodiment/RT-X \citep{openx2023rtx}, OpenVLA \citep{kim2024openvla},
Octo \citep{octo2024}, and OpenVLA-OFT\citep{kim2025oft} expanded cross-embodiment training and policy adaptation.
Behavior Transformer \citep{shafiullah2022bet}, ACT \citep{zhao2023act}, and Diffusion Policy \citep{chi2023diffusion,wang2025robobertendtoendmultimodalrobotic,wolf2025diffusion} further predict
temporally coherent action sequences from a single observation,
supporting multimodal behavior and less frequent policy queries.
Building on these policies, our  \textsc{CHASE} augments the native
training objective with controller-space supervision over candidate
executed prefixes. Its formulation supports direct-regression,
diffusion-style, and flow-matching policies that expose a
differentiable clean-action estimate and a controller-consistent
action decoder.

\paragraph{Chunked execution and trajectory-level supervision.}
RTC \citep{black2025rtcneurips} freezes committed actions and inpaints remaining chunks during asynchronous inference, while BID \citep{liu2025bid} selects test-time chunks to balance coherence and reactivity.
Temporal Action Selection combines predictions across observations, LiPo smooths chunk transitions, and Training-Time Action Conditioning conditions generation on committed actions \citep{weng2025tas,son2025lipo,black2025trainingtime}.
More closely related, REMAC uses masked chunk training and prefix-preserving sampling to address asynchronous execution inconsistency \citep{wang2026remac}.
Trajectory-level alternatives employ optimal transport or differentiable temporal alignment \citep{haldar2023rot,cuturi2017soft}, represented here by a controller-space soft-DTW baseline.
In contrast, \textsc{CHASE} supervises the composed \(SE(3)\) pose and gripper effects of candidate executed prefixes without altering the native policy objective or inference procedure.

\paragraph{Execution horizons and structured supervision.}
PACE selects when to replan from the predicted speed profile~\citep{nie2026pace}. DASH-ACT combines prefix reconstruction with a learned selector~\citep{cao2026dashact}, and AnyH conditions generation on a requested horizon~\citep{fang2026anyh}. CHASE trains one prediction against several prefix lengths and leaves the choice to the existing controller (Table~\ref{tab:position}).
Furthermore, prior work introduces temporal structure through latent segmentation, compositional skills, keypose hierarchies, trajectory matching, and critical-motion representations \citep{kipf2019compile,haldar2023rot,yu2024bikc,liu2026stair}.
SAGE infers latent stages using a hidden Markov decision process \citep{wu2025sage}, while StageACT provides task-stage inputs to reduce action ambiguity \citep{lee2025stageact}.
Unlike explicit stage modeling, \textsc{CHASE} adjusts command-group penalties using causal windows of demonstrated translation, rotation, and gripper activity.
These weights approximate local command relevance without stage labels or semantic stage inference, while a uniform component protects low-activity groups.
Prefix supervision remains the primary objective, with reference-conditioned weighting as a refinement.

\begin{table}[t]
\centering\small
\setlength{\tabcolsep}{3pt}
\begin{tabular*}{\linewidth}{@{\extracolsep{\fill}}lll@{}}
\toprule
Method & Training & Execution \\
\midrule
RTC~\citep{black2025rtcneurips} & Unchanged & Inpaint suffix \\
Conditioning~\citep{black2025trainingtime} & Learn suffix & Supply prefix \\
REMAC~\citep{wang2026remac} & Mask chunks & Preserve prefix \\
DASH-ACT~\citep{cao2026dashact} & Learn selector & Choose length \\
AnyH~\citep{fang2026anyh} & Condition on length & Request length \\
CHASE & Score prefixes & Unchanged \\
\bottomrule
\end{tabular*}
\caption{The first three methods coordinate overlapping chunks. The last three train for multiple execution lengths.}
\label{tab:position}
\end{table}

\section{Method}
\label{sec:method}

We use \(H\) for the prediction horizon, \(k\) for a candidate prefix length during training, and \(e\) for the length actually executed. CHASE compares requested commands in the controller's coordinate system.

\subsection{Policy-Agnostic Action-Chunk Supervision}
\label{sec:problem_setup}

At time $t$, let $A_{t:t+H-1}^{n,*}$ denote the
demonstrated normalized action chunk associated
with policy context $x_t$:
\begin{equation}
A^{n,*}_{t:t+H-1}
=
[a^{n,*}_{t},\ldots,a^{n,*}_{t+H-1}]
\in\mathbb{R}^{H\times D_a}.
\label{eq:reference_chunk}
\end{equation}
We omit \(t\) subscript below when it is unambiguous.
Action-chunked policies use different native output parameterizations.
A direct-regression policy predicts a clean action chunk and commonly
optimizes
\begin{equation}
\mathcal{L}_{\mathrm{reg}}
=
\frac{1}{H}
\sum_{i=0}^{H-1}
\ell\!\left(
\hat a^{n}_{i},
a^{n,*}_{i}
\right),
\label{eq:direct_regression}
\end{equation}
where \(\ell\) may be an \(\ell_1\), \(\ell_2\), or Huber penalty \citep{huber1964robust}.
Diffusion and flow-matching policies instead regress a native
noise-, score-, denoising-, or velocity-field target at a sampled
generative time.
We therefore denote the native objective of the underlying policy
generically by
\begin{equation}
\mathcal{L}_{\mathrm{base}}(\theta)
=
\mathbb{E}_{\zeta}
\left[
\ell_{\mathrm{native}}
\left(
F_\theta(Z_\zeta,\zeta,x_t),
Y_\zeta^*
\right)
\right].
\label{eq:generic_base_objective}
\end{equation}
Here, \(\zeta\) represents the native training randomness, such as a
diffusion or flow time and sampled noise; \(Z_\zeta\) is the
corresponding corrupted or interpolated action variable; and
\(Y_\zeta^*\) is the native supervision target. For direct regression,
\(\zeta\) and \(Z_\zeta\) are absent, and
Eq.~\eqref{eq:generic_base_objective} reduces to
Eq.~\eqref{eq:direct_regression}.

Although these objectives differ in parameterization, they do not
explicitly evaluate the controller-space discrepancy produced by
composing the prefix that may be executed before replanning.
To define a common prefix objective, we require the policy
parameterization to expose a differentiable estimate of the clean
normalized action chunk:
\begin{equation}
\hat A_{\theta}^{n,\mathrm{cl}}(\zeta)
=
\Psi_\zeta
\left(
Z_\zeta,
F_\theta(Z_\zeta,\zeta,x_t)
\right).
\label{eq:clean_action_estimator}
\end{equation}
For direct regression, \(\hat A_{\theta}^{n,\mathrm{cl}}\) is the
policy output itself. For example, for diffusion with
\(Z_\nu=\alpha_\nu A^{n,*}+\sigma_\nu\epsilon\) and native
noise estimate \(\hat\epsilon_\theta\), the algebraic reconstruction is
\(\hat A_{\theta}^{n,\mathrm{cl}}
=(Z_\nu-\sigma_\nu\hat\epsilon_\theta)/\alpha_\nu\)
where \(\alpha_\nu>0\). For straight-line flow matching~\citep{lipman2022flow} with
\(Z_\nu=(1-\nu)\epsilon+\nu A^{n,*}\) and predicted velocity
\(\hat U_\theta\), it is
\(\hat A_{\theta}^{n,\mathrm{cl}}=Z_\nu+(1-\nu)\hat U_\theta\).
These constructions reuse the native sampled generative time and
model prediction, without a second policy forward pass.

\textsc{CHASE} is evaluated on \(\hat A_{\theta}^{n,\mathrm{cl}}\),
retaining the native objective. Because the reconstruction Jacobian
\(J_\nu=\partial\hat A^{n,\mathrm{cl}}/\partial\hat Y_\theta\)
varies with generative time, a fixed auxiliary coefficient does not
guarantee equal gradient strength across times. Our diffusion-style
Jacobian-normalization control is reported in
Section~\ref{sec:objective_ablation}.

\subsection{Controller-Decoded Commands}
\label{sec:controller_commands}

The effect of an action chunk should be measured in coordinates that
correspond to commands received by the robot controller.

Let $\hat A_{\theta}^{n,\mathrm{cl}}
=
[\hat a^{n,\mathrm{cl}}_0,\ldots,
 \hat a^{n,\mathrm{cl}}_{H-1}]$.
We decode the estimated and demonstrated clean actions as
$(\hat\xi_i,\hat g_i)
=
\phi_{c,d}(\hat a^{n,\mathrm{cl}}_i)$ and
$(\xi_i^*,g_i^*)
=
\phi_{c,d}(a^{n,*}_i)$,
where \(\phi_{c,d}=S_c\circ U_d\). Here, \(U_d\) applies dataset-specific unnormalization and \(S_c\)
maps the result into the convention and scaling used by the controller. In our implementations, policies evaluated on the same benchmark share
the same decoding map. The decoder first reverses the dataset action
normalization, then separates the command into three-dimensional
translation, three-dimensional rotation, and a scalar gripper command.
Translation and rotation are converted to the common body-frame
increment convention used below, and the gripper command is mapped to
\([0,1]\). Direct-regression policies apply this decoder to their
predicted clean actions, whereas diffusion- and flow-based policies
first reconstruct a differentiable clean-action estimate and then use
the same controller-space decoder. Predicted and demonstrated actions
are always decoded with identical maps.

The pose command is represented as a twist
\(\xi_i=[v_i^\top,\omega_i^\top]^\top\in\mathbb{R}^6\), where \(v_i\in\mathbb{R}^{3}\) is the \emph{translational twist}
coordinate and \(\omega_i\in\mathbb{R}^{3}\) the rotational twist
coordinate. They must not be confused with literal Cartesian
translation and rotation-vector command fields. If the controller
command is an incremental pose \((\Delta p_i,\Delta R_i)\), a
consistent conversion is
\(\omega_i=\Log_{SO(3)}(\Delta R_i)^\vee\) and
\(v_i=J_l(\omega_i)^{-1}\Delta p_i\), where \(J_l\) is the
\(SO(3)\) left Jacobian, defined by
\(\Exp_{SE(3)}(\xi_i^\wedge)
=\begin{bmatrix}\Delta R_i&J_l(\omega_i)v_i\\0&1\end{bmatrix}\).
If the controller already outputs twists, no conversion is needed.
The scalar \(g_i\in[0,1]\) is the continuous gripper command, with
\(g_i=1\) denoting closed and \(g_i=0\) open. The convention and the
pose-to-twist conversion must match the deployed controller for the
surrogate to have the stated interpretation.

We assume a consistent body-frame increment convention,
\begin{equation}
T_{i+1}
=
T_i
\Exp_{SE(3)}\!\left(\xi_i^\wedge\right),
\label{eq:body_frame_increment}
\end{equation}
where \((\cdot)^\wedge\) maps a twist vector to
\(\mathfrak{se}(3)\). 

\subsection{Robust Group Metrics}
\label{sec:group_metrics}

Translation, rotation, and gripper discrepancies have different units
and scales. We define the command groups
$\mathcal{G}
=
\{\mathrm{trans},\mathrm{rot},\mathrm{grip}\}$
and assign each group a fixed diagonal metric \(W_g\). Throughout, \(\|x\|_{W_g}^{2}:=x^\top W_g x\) (not \(\|W_gx\|_2^2\)).

For coordinate \(m\) in group \(g\), let
\(\mathcal{Y}_{g,m}\) denote the corresponding controller-space
feature values extracted from the training demonstrations.
For translation and rotation, these values are the decoded command
coordinates \(v_{i,m}^*\) and \(\omega_{i,m}^*\), respectively.
For the gripper group, the two coordinates correspond to the endpoint
state and average prefix occupancy introduced in the next subsection.
More precisely, for each training chunk \(c\) and action index \(i\), the translation and rotation pools contain all decoded \(v^*_{c,i,m}\) and \(\omega^*_{c,i,m}\). The two gripper pools collect \(g^*_{c,k-1}\) and \(k^{-1}\sum_{i<k}g^*_{c,i}\), respectively, over all training chunks and candidate horizons. Thus \(W_{\mathrm{trans}},W_{\mathrm{rot}}\in\mathbb R^{3\times3}\) and \(W_{\mathrm{grip}}\in\mathbb R^{2\times2}\).

We estimate the scale of each coordinate using the median absolute
deviation:
\begin{equation}
\widehat{\sigma}_{g,m}
=
1.4826
\operatorname*{median}_{y\in\mathcal{Y}_{g,m}}
\left|
y-
\operatorname*{median}_{y'\in\mathcal{Y}_{g,m}}y'
\right|.
\label{eq:robust_group_scale}
\end{equation}
The factor \(1.4826\) makes the MAD consistent with standard deviation
under a Gaussian reference model \citep{rousseeuw1993alternatives}.

We then define
$W_g
=
\operatorname{diag}
\left(
w_{g,1},\ldots,w_{g,d_g}
\right)$,
where
\begin{equation}
w_{g,m}
=
\operatorname{clip}
\left(
\frac{1}
{\widehat{\sigma}_{g,m}^{\,2}+\epsilon_W},
w_{\min},
w_{\max}
\right).
\label{eq:group_metric_weight}
\end{equation}
The clipping bounds prevent high-variance coordinates from being
effectively ignored and near-constant coordinates from receiving
excessively large penalties. All metric statistics are computed once
from the training demonstrations and remain fixed.

\subsection{Command-Prefix Discrepancy}
\label{sec:prefix_discrepancy}

The policy predicts \(H\) actions, but deployment may execute only a
prefix before replanning. Let
$\mathcal{K}
\subseteq
\{1,\ldots,H\}$
be the set of plausible execution horizons, with prior
$q_k\geq 0,
\sum_{k\in\mathcal{K}}q_k=1$.
We use \(q_k=1/|\mathcal{K}|\) when no scheduler-specific
distribution is available.

\paragraph{Composed pose-prefix discrepancy.}
For each \(k\in\mathcal{K}\), we compose the first \(k\) predicted
and demonstrated pose increments:
\begin{equation}
\hat T_k
=
\prod_{i=0}^{k-1}
\Exp_{SE(3)}(\hat\xi_i^\wedge),
\quad
T_k^*
=
\prod_{i=0}^{k-1}
\Exp_{SE(3)}((\xi_i^*)^\wedge).
\label{eq:se3_prefix_composition}
\end{equation}
The products follow the temporal convention in
Eq.~\eqref{eq:body_frame_increment}. Their relative transform is
$E_k
=
(T_k^*)^{-1}\hat T_k$.
We map this discrepancy to the tangent space and apply prefix-energy
normalization:
\begin{equation}
\Delta\xi_k
=
\frac{1}{\sqrt{k}}
\Log_{SE(3)}(E_k)^\vee
=
\begin{bmatrix}
\Delta v_k\\
\Delta\omega_k
\end{bmatrix}.
\label{eq:normalized_prefix_twist}
\end{equation}
The translation and rotation discrepancies are $d_k^{\mathrm{trans}}
=
\|\Delta v_k\|_{W_{\mathrm{trans}}}^{2}$, and
$d_k^{\mathrm{rot}}
=
\|\Delta\omega_k\|_{W_{\mathrm{rot}}}^{2}$.
This construction evaluates the composed pose effect of the executed
prefix and avoids directly subtracting arbitrary rotation coordinates.

\paragraph{Gripper endpoint and occupancy discrepancy.}
Gripper behavior depends both on the state reached at the end of a
prefix and on when the gripper opens or closes. For a gripper sequence
\(G=[g_0,\ldots,g_{H-1}]\), define
\begin{equation}
\Gamma_k(G)
=
\begin{bmatrix}
g_{k-1}\\[1mm]
\displaystyle
\frac{1}{k}\sum_{i=0}^{k-1}g_i
\end{bmatrix}.
\label{eq:gripper_prefix_feature}
\end{equation}
The first coordinate is the endpoint state and the second is the
average closed occupancy over the prefix. The gripper discrepancy is $d_k^{\mathrm{grip}}
=
\left\|
\Gamma_k(\hat G)-\Gamma_k(G^*)
\right\|_{W_{\mathrm{grip}}}^{2}$.
Using continuous controller commands preserves differentiability before any deployment-time gripper thresholding. For the separate, non-training gripper-timing diagnostic, the operational event definition is threshold crossings of \(g=0.5\); corresponding open-to-close (or close-to-open) transitions are compared in temporal order, and unmatched transitions receive penalty \(H\). Transition matching is a reporting convention for the diagnostic, not part of the differentiable training objective.

\subsection{Horizon-Conditioned Reference Weighting}
\label{sec:reference_weighting}

The relevance of translation, rotation, and gripper errors can change
throughout a task. Rather than predicting a discrete phase, CHASE uses the local composition of demonstrated commands to modulate
the relative group penalties near each candidate horizon. This signal
is a label-free proxy for local command relevance.

For \(k\in\mathcal{K}\), define a causal window
$\mathcal{W}_k
=
\{\max(0,k-L),\ldots,k-1\}$,
with recency weights
$\rho_{k,i}
=
\gamma^{k-1-i},
\quad
0<\gamma\leq 1$.
The demonstrated activity of each group is
$\eta_i^{\mathrm{trans},*} = \|v_i^*\|_{W_{\mathrm{trans}}}^{2}$,
$\eta_i^{\mathrm{rot},*} =
\|\omega_i^*\|_{W_{\mathrm{rot}}}^{2}$,
$\eta_i^{\mathrm{grip},*} =
|g_i^*-g_{i-1}^*|^2$.
For \(i=0\), \(g_{-1}^*\) is the observed gripper state immediately
before the predicted chunk.

The local reference activity at horizon \(k\) is
$a_k^g
=
\frac{
\sum_{i\in\mathcal{W}_k}
\rho_{k,i}\eta_i^{g,*}
}{
\sum_{i\in\mathcal{W}_k}\rho_{k,i}
}$.
This local statistic avoids cancellation between opposing motions and
prevents early activity from necessarily dominating a later horizon.

To compare activities across groups, we compute the fixed scale
$c_g
=
\max\left\{
Q_{0.75}(\mathcal{A}_g^+),
c_{\min}
\right\},
\mathcal{A}_g^+
=
\{a_k^g:a_k^g>0\}$,
using the training demonstrations. The normalized reference-activity score is
\begin{equation}
s_k^g
=
\clip\!\left(
\frac{a_k^g}{c_g+\epsilon_s},
0,
s_{\max}
\right).
\label{eq:normalized_stage_score}
\end{equation}
We obtain an adaptive distribution over command groups:
\begin{equation}
\widetilde{\pi}_k^g
=
\frac{\exp(s_k^g/T_\pi)}
{\sum_{h\in\mathcal{G}}\exp(s_k^h/T_\pi)}.
\label{eq:group_softmax}
\end{equation}

To avoid suppressing inactive-looking but precision-critical groups,
we mix the adaptive distribution with a uniform component:
\begin{equation}
w_k^g
=
(1-\alpha)
+
\alpha|\mathcal{G}|\widetilde{\pi}_k^g,
\qquad
0\leq\alpha\leq1.
\label{eq:adaptive_group_weight}
\end{equation}
Importantly, low local activity does not remove a command group from
the objective. The uniform mixture guarantees $w_k^g \geq 1-\alpha$,
and hence a strictly positive baseline when \(\alpha<1\); the nonzero-floor guarantee does not hold at \(\alpha=1\). This safeguard is
intended for low-amplitude but precision-critical behavior, such as
fine rotational alignment or maintaining a closed gripper state.
Local reference activity therefore modulates the penalties rather than
serving as a hard estimate of causal task importance.

These weights have unit mean across groups:
$\frac{1}{|\mathcal{G}|}
\sum_{g\in\mathcal{G}}w_k^g
=
1$.
The reference-conditioned risk at horizon \(k\) is
$r_k
=
\frac{1}{|\mathcal{G}|}
\sum_{g\in\mathcal{G}}
w_k^g d_k^g$.
All weights depend only on demonstrated commands. We call the variant with \(w_k^g=1\) for every group and horizon \textbf{CHASE-U}, and use it for an ablation study in the experimental section.

\subsection{Horizon-Robust Aggregation}
\label{sec:horizon_aggregation}

A mean over horizons can obscure a small number of high-discrepancy
prefixes. We therefore use the soft worst-case objective
\begin{equation}
\mathcal{L}_{\mathrm{CHASE}}(\zeta)
=
\tau
\log
\left[
\sum_{k\in\mathcal{K}}
q_k
\exp\left(
\frac{r_k(\zeta)}{\tau}
\right)
\right],
\label{eq:chase_objective}
\end{equation}
where \(\tau>0\) controls the concentration on high-risk horizons.
The objective approaches a prior-weighted horizon mean for large \(\tau\) and the maximum risk among horizons with \(q_k>0\) as \(\tau\rightarrow0^+\). Its derivative with respect to each risk is \(\partial\mathcal L_{\mathrm{CHASE}}/\partial r_k=q_k e^{r_k/\tau}/\sum_j q_j e^{r_j/\tau}\), emphasizing high-risk prefixes while retaining supervision for positive-prior horizons.

The complete policy-agnostic training objective is
\begin{equation}
\mathcal{L}(\theta)
=
\mathcal{L}_{\mathrm{base}}(\theta)
+
\lambda_{\mathrm{R}}
\mathbb{E}_{\zeta}
\left[
\mathcal{L}_{\mathrm{CHASE}}(\zeta)
\right],
\label{eq:complete_training_objective}
\end{equation}
where \(\lambda_{\mathrm{R}}\geq0\).
The expectation uses the same native training sample \(\zeta\) as
Eq.~\eqref{eq:generic_base_objective}. Thus, direct-regression,
diffusion, and flow-matching policies preserve their original learning
objectives and differ only in how
\(\hat A_{\theta}^{n,\mathrm{cl}}\) is reconstructed.

\begin{table}[t]
\centering
\scriptsize
\setlength{\tabcolsep}{3pt}
\begin{tabular}{lcccc}
\toprule
Objective & Prefixes & Soft max & \(SE(3)\)+grip & Ref. weight \\
\midrule
Pointwise BC & -- & -- & -- & -- \\
Mean-prefix & all & -- & -- & -- \\
Soft worst-case & all & yes & -- & -- \\
\textsc{CHASE}-U & all & yes & yes & -- \\
CHASE & all & yes & yes & yes \\
\bottomrule
\end{tabular}
\caption{Component matrix for the principal design sequence. ``--'' indicates an absent component.}
\label{tab:component_matrix}
\end{table}

\subsection{Early Actions and Cross-Step Errors}
\label{sec:interpretation_complexity}
Early actions appear in more prefixes. To separate this effect from interactions across time, consider an additive proxy with step errors \(\delta_i\) and Euclidean squared loss. Expanding the mean normalized prefix error gives
\[
\begin{aligned}
\sum_k\frac{q_k}{k}\Big\|\sum_{i<k}\delta_i\Big\|^2
&=\sum_i b_i\|\delta_i\|^2+
2\sum_{i<j}b_j\delta_i^\top\delta_j,\\
b_i&=\sum_{k\in\mathcal K:\,k>i}q_k/k.
\end{aligned}
\]
The first term gives early errors larger weights. The second distinguishes errors that cancel from errors that reinforce each other. Independent step weighting captures only the first term. This identity holds for the additive proxy. CHASE also accounts for pose composition and uses a soft maximum over horizons.

For independent zero-mean additive errors with equal covariance, the \(1/\sqrt{k}\) factor keeps the variance of the normalized sum constant. A persistent bias still grows as \(\sqrt{k}\). This argument motivates the scaling in Eq.~\eqref{eq:normalized_prefix_twist} and makes no assumption about physical tracking accuracy.

\paragraph{Cost.}
Running pose products, gripper sums, and rolling activity statistics give linear cost in \(H\) for fixed command dimension. CHASE adds no learned parameters or extra policy forward pass. Training time and peak memory in our overhead check were \(1.07\times\) and \(1.03\times\) the baseline values. The loss is discarded at inference.

\begin{table*}[t]

\centering
\scriptsize
\setlength{\tabcolsep}{4pt}

\begin{minipage}[t]{0.56\textwidth}
\vspace{0pt}
\centering
\textbf{Panel A: LIBERO-Plus success across base policies}

\vspace{3pt}
\renewcommand{\arraystretch}{1.0}
\resizebox{\linewidth}{!}{%
\begin{tabular}{llccccc}
\toprule
Base policy & Objective & Goal & Object & Spatial & Long & Avg. \\
\midrule
QwenOFT
& Base
& 75.2 & 78.4 & 82.3 & 64.9 & 75.2 \\
& + \textsc{CHASE}
& \textbf{78.0}\gain{2.8}
& \textbf{81.1}\gain{2.7}
& \textbf{84.0}\gain{1.7}
& \textbf{69.4}\gain{4.5}
& \textbf{78.1}\gain{2.9} \\
\midrule
OpenVLA-OFT
& Base
& 73.6 & 76.2 & 79.0 & 62.4 & 72.8 \\
& + \textsc{CHASE}
& \textbf{76.1}\gain{2.5}
& \textbf{78.5}\gain{2.3}
& \textbf{81.4}\gain{2.4}
& \textbf{66.8}\gain{4.4}
& \textbf{75.7}\gain{2.9} \\
\midrule

ACT
& Base
& 71.0 & 73.2 & 76.4 & 61.0 & 70.4 \\
& + \textsc{CHASE}
& \textbf{73.5}\gain{2.5}
& \textbf{75.6}\gain{2.4}
& \textbf{78.7}\gain{2.3}
& \textbf{64.9}\gain{3.9}
& \textbf{73.2}\gain{2.8} \\
\midrule

Diffusion Policy
& Base
& 74.8 & 76.9 & 80.2 & 63.7 & 73.9 \\
& + \textsc{CHASE}
& \textbf{77.0}\gain{2.2}
& \textbf{79.2}\gain{2.3}
& \textbf{82.0}\gain{1.8}
& \textbf{67.6}\gain{3.9}
& \textbf{76.5}\gain{2.6} \\
\bottomrule
\end{tabular}%
}
\end{minipage}
\hfill
\begin{minipage}[t]{0.2749\textwidth}
\vspace{0pt}
\centering
\textbf{Panel B: RoboCasa tabletop success}

\vspace{3pt}
\renewcommand{\arraystretch}{1.52}
\resizebox{\linewidth}{!}{%
\begin{tabular}{lcc}
\toprule
Task & QwenOFT & QwenOFT+ CHASE \\
\midrule
CupToDrawer
& 60
& \textbf{66}\gain{6} \\

PotatoToMicrowave
& 2
& \textbf{14}\gain{12} \\

BottleToCabinet
& 58
& \textbf{64}\gain{6} \\

CuttingboardToPan
& 60
& \textbf{68}\gain{8} \\

PlacematToBowl
& 48
& \textbf{60}\gain{12} \\

TrayToTieredshelf
& 20
& \textbf{29}\gain{9} \\
\midrule

\textbf{Average}
& \textbf{41.3}
& \textbf{50.2}\gain{8.9} \\
\bottomrule
\end{tabular}%
}
\end{minipage}
\caption{
Task success across benchmarks and policy families.
Panel (a) reports LIBERO-Plus success across four policy
families, and Panel (b) reports six RoboCasa tabletop tasks.
Results are mean success rates (\%) over five independently
trained seeds.
}
\label{tab:task_success}
\end{table*}

\section{Experiments}
\label{sec:experiments}

We evaluate \textsc{CHASE} through five questions:
    \textbf{RQ1}: Does \textsc{CHASE} improve closed-loop task success without changing inference?
    \textbf{RQ2}: Does command-prefix supervision improve robustness to changes in the executed horizon?
    \textbf{RQ3}: Do controller-space command-prefix diagnostics track performance under cadence shift?
    \textbf{RQ4}: Does locally aligned and calibrated reference weighting outperform uniform, fixed, raw-magnitude, and temporally misaligned weighting?
    \textbf{RQ5}: Does it also perform well in real-world robot experiments?

\subsection{Experimental Setup}
\label{sec:exp_setup}

\paragraph{Benchmarks and policies.}
On LIBERO-Plus~\citep{fei2025liberoplus}, we evaluate QwenOFT~\citep{community2026starvlalegolikecodebasevisionlanguageaction},
OpenVLA-OFT~\citep{kim2025oft}, ACT~\citep{zhao2023act}, and
Diffusion Policy~\citep{chi2023diffusion} on Goal, Object, Spatial, and Long.
We also test QwenOFT on six RoboCasa tabletop tasks~\citep{robocasa2024}
that require contact, orientation alignment, and precise gripper timing.
We compare each policy with its own baseline, changing only the training loss.
For Diffusion Policy, we retain the denoising loss and apply
\textsc{CHASE} to the differentiable clean-action estimate.

\paragraph{Training settings.}
We use eight NVIDIA H100 GPUs with 80\,GB each. All policies predict
\(H=8\) actions. Unless ablated, we use \(\mathcal K=\{1,\ldots,8\}\),
\(q_k=1/8\), \(L=4\), \(\gamma=0.8\), \(\alpha=0.6\), \(T_\pi=0.5\),
\(s_{\max}=4.0\), \((w_{\min},w_{\max})=(0.1,10)\),
\(c_{\min}=10^{-4}\), \(\tau=0.15\), and \(\lambda_{\mathrm R}=0.10\).
We estimate the group metrics and positive-activity percentile scales
once from the training demonstrations and keep them fixed.

\paragraph{Evaluation protocols.}
Table~\ref{tab:task_success} uses the full benchmark configuration.
For the controlled Long study (Tables~\ref{tab:cadence_shift}
and~\ref{tab:objective_design_ablation}), we train separate QwenOFT
checkpoints, restrict initialization ranges, and fix observation
conditions. We compare success rates only within each protocol.
We hold
demonstrations, seeds, training budgets, checkpoint selection, and
evaluation conditions fixed across objectives. We also match initial states
when deterministic restoration permits.
We report mean success over five independent training seeds in simulation.
For each fixed horizon in Table~\ref{tab:cadence_shift}, we run
100 rollouts per seed and objective, for 500 in total. We first average success at \(e\in\{1,2,4\}\) within each
seed to obtain \emph{Short Avg.}, then compute its mean and standard
deviation (SD) across seeds. We give SDs where available. Success rates are percentages and gains are in percentage points.

\paragraph{Objectives.}
Table~\ref{tab:component_matrix} summarizes the main variants.
Pointwise behavior cloning (BC) scores actions independently.
Mean-prefix risk averages the prefix losses. Soft worst-case risk
replaces the mean with log-sum-exp. We use \textsc{CHASE}-U for the uniform
variant in Table~\ref{tab:component_matrix}. It compares composed
\(SE(3)\) poses and gripper features with equal group weights.
Full \textsc{CHASE} adjusts these weights using the demonstration.

\subsection{Closed-Loop Task Success}
\label{sec:main_success}

For \textbf{RQ1}, \textsc{CHASE} improves average LIBERO-Plus success
by 2.6--2.9 points across all four policy families with unchanged
inference (Table~\ref{tab:task_success}). Each policy gains most on
Long, by 3.9--4.5 points. On RoboCasa, success increases from
41.3\% to 50.2\%, with gains on all six tasks. PotatoToMicrowave
remains challenging even after a 12-point gain, reaching only 14\%.

\begin{table*}[t]
\centering
\small
\setlength{\tabcolsep}{3pt}
\renewcommand{\arraystretch}{1.08}
\begin{tabular*}{\textwidth}
{@{\extracolsep{\fill}}lccccccc@{}}
\toprule
& \multicolumn{4}{c}{Fixed execution horizon}
& \multicolumn{2}{c}{Short-horizon evaluation}
& Variable horizon \\
\cmidrule(lr){2-5}
\cmidrule(lr){6-7}
\cmidrule(l){8-8}
Objective
& $e=1$
& $e=2$
& $e=4$
& $e=8$
& Short Avg. $\uparrow$
& Shift Drop $\downarrow$
& Random $e$ $\uparrow$ \\
\midrule
Pointwise BC
& 72.4 (362) & 76.8 (384) & 81.2 (406) & 92.2 (461)
& $76.8\pm2.3$ & 15.4 & 80.7 \\

Mean-prefix
& 75.0 (375) & 79.4 (397) & 84.0 (420) & 92.4 (462)
& 79.5 & 12.9 & --- \\

Soft worst-case
& 77.6 (388) & 82.0 (410) & 86.2 (431) & 92.6 (463)
& 81.9 & 10.7 & --- \\

\textsc{CHASE}-U
& 79.2 (396) & 83.8 (419) & 88.0 (440) & 92.8 (464)
& $83.7\pm1.7$ & 9.1 & 86.0 \\

\textsc{CHASE}
& \textbf{80.6 (403)}
& \textbf{85.0 (425)}
& \textbf{89.4 (447)}
& 93.2 (466)
& $\mathbf{85.0\pm1.6}$
& \textbf{8.2}
& \textbf{87.4} \\
\midrule

Diagonal-matched
& 72.8 (364) & 77.2 (386) & 81.4 (407)
& \textbf{93.8 (469)}
& 77.1 & 16.7 & --- \\

Fixed-scale temporal risk
& 77.4 (387) & 82.2 (411) & 86.8 (434) & 92.2 (461)
& 82.1 & 10.1 & --- \\

First four actions
& --- & --- & --- & ---
& $80.6\pm2.0$ & --- & --- \\

Exponential weights
& --- & --- & --- & ---
& $81.3\pm1.9$ & --- & --- \\
\bottomrule
\end{tabular*}
\caption{
QwenOFT success (\%) on the controlled LIBERO-Plus Long
suite with $H=8$. Each fixed horizon uses 100 rollouts
per seed across five training seeds. Parentheses give
successful rollouts out of 500. Short Avg. averages
$e\in\{1,2,4\}$ within each seed, with across-seed SD
where available. Shift Drop is the difference between
$e=8$ success and Short Avg. in percentage points.
Random $e$ samples uniformly from $\{1,2,4,8\}$
at each replan.
}
\label{tab:cadence_shift}
\label{tab:dynamic_horizon}
\end{table*}

\subsection{Robustness to Horizon Changes}
\label{sec:cadence_shift}

For \textbf{RQ2}, we vary how many of the eight predicted actions the
controller executes before replanning. We reuse each checkpoint
across all fixed and random schedules without adaptation.

\paragraph{Fixed horizons.}
We fix \(e\in\{1,2,4,8\}\) throughout each episode.
When \(e\) falls from 8 to 1, success drops by 19.8 points for BC
and by 12.6 points for \textsc{CHASE} (Table~\ref{tab:cadence_shift}).
Short Avg. increases from 76.8\% to 85.0\%.
\textsc{CHASE}-U accounts for 6.9 of the 8.2 points, and activity
weighting adds 1.3 points. We treat this last gain as a point estimate.
At \(e=8\), \textsc{CHASE} gains only 1.0 point over BC and trails
the diagonal-matched control by 0.6 points. The benefit is concentrated at short horizons.

\paragraph{Variable horizons.}
At every replan, we independently sample
\(e_t\sim\operatorname{Uniform}\{1,2,4,8\}\).
Success rises from 80.7\% for BC to 86.0\% for \textsc{CHASE}-U
and 87.4\% for \textsc{CHASE}, a further 1.4 points with activity
weighting. These results support robustness to changes in executed
length under the tested schedules. The random schedule does not
simulate measured inference delays.

\paragraph{Early-action weighting.}
We apply normalized weights to the native step losses, either
emphasizing the first four actions or using weights proportional to \(0.8^i\).
We match auxiliary loss scales at a shared initialization on a
training subset and then fix them. Their Short Avg. scores are 80.6\%
and 81.3\%, respectively. The stronger control gains 4.5 points
over BC but remains 2.4 points below \textsc{CHASE}-U.
Thus, temporal emphasis recovers part of the gain. As shown in
Section~\ref{sec:interpretation_complexity}, independent weights
cannot capture how errors across steps cancel or reinforce each other.

\begin{table}[t]
\centering
\small
\setlength{\tabcolsep}{2pt}
\renewcommand{\arraystretch}{1.03}
\begin{tabular*}{\linewidth}
{@{\extracolsep{\fill}}lrrr@{}}
\toprule
Objective
& WPDE $\downarrow$
& $e=4$ $\uparrow$
& Short Avg. $\uparrow$ \\
\midrule
Pointwise BC
& 0.621 & 81.2 & $76.8\pm2.3$ \\

Mean-prefix
& 0.528 & 84.0 & 79.5 \\

Soft worst-case
& 0.476 & 86.2 & 81.9 \\

\textsc{CHASE}-U
& 0.447 & 88.0 & $83.7\pm1.7$ \\

\textsc{CHASE}
& \textbf{0.424}
& \textbf{89.4}
& $\mathbf{85.0\pm1.6}$ \\
\midrule
Action smoothness
& 0.574 & 82.0 & 77.6 \\

Acceleration regularization
& 0.589 & 81.8 & 77.4 \\

Controller-space soft-DTW
& 0.501 & 84.5 & 80.0 \\

Final prefix only
& 0.552 & 83.0 & 78.5 \\

Fixed horizon ($k=4$)
& 0.505 & 85.2 & 80.3 \\

Diagonal-matched
& 0.541 & 81.4 & 77.1 \\

Fixed-scale temporal risk
& 0.468 & 86.8 & 82.1 \\

No energy normalization
& 0.520 & 82.6 & 78.2 \\
\bottomrule
\end{tabular*}
\caption{
Objective ablations with QwenOFT on Long.
WPDE uses the same 500 held-out chunks and uniform
group weights for all methods. Success rates (\%)
are averaged across five training seeds, with SD
where available.
}
\label{tab:objective_design_ablation}
\end{table}

\subsection{Command-Prefix Errors and Success}
\label{sec:prefix_analysis}

For \textbf{RQ3}, we evaluate all 13 objectives in
Table~\ref{tab:objective_design_ablation} on the same 500 held-out
chunks from Long. For every method, we compose the decoded pose increments
in \(SE(3)\) and compare gripper endpoint and occupancy using
Eq.~\eqref{eq:gripper_prefix_feature}. We define the Prefix Discrepancy
Error (PDE) for group \(g\) as \(\mathrm{PDE}_g(k)=d_k^g\).
We use equal group weights for all methods, including those trained
with activity weighting. The mean across groups and the Worst-Prefix
Discrepancy Error (WPDE) are
  $\mathrm{PDE}(k)=\frac{1}{|\mathcal G|}\sum_{g\in\mathcal G}d_k^g$,
  $\mathrm{WPDE}=\max_{k\in\mathcal K}\mathrm{PDE}(k)$.
  
On gripper-sensitive segments, we also measure the absolute
step difference between matched transitions of the same direction.
A missing or extra transition incurs a penalty of \(H\) steps.

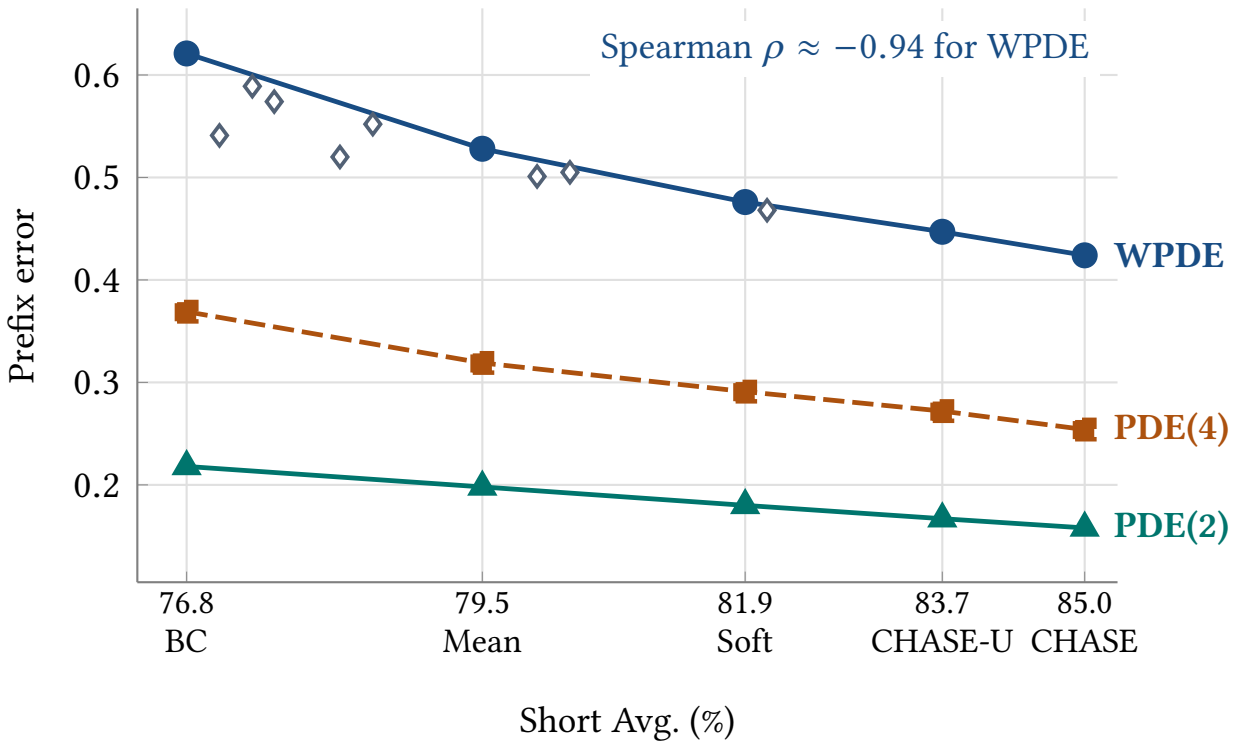
\begin{figure}[t]
\centering
\definecolor{chWorst}{HTML}{184C83}
\definecolor{chFour}{HTML}{AC510E}
\definecolor{chTwo}{HTML}{00756D}
\definecolor{chOther}{HTML}{526175}
\begin{tikzpicture}
\begin{axis}[
  scale only axis, width=0.765\linewidth, height=108pt,
  xmin=76.35,xmax=85.30,ymin=0.105,ymax=0.665,
  axis lines*=left,axis line style={black!50,thin},
  xtick={76.8,79.5,81.9,83.7,85.0},
  xticklabels={{76.8\\BC},{79.5\\Mean},{81.9\\Soft},{83.7\\\textsc{CHASE}-U},{85.0\\\textsc{CHASE}}},
  ytick={0.2,0.3,0.4,0.5,0.6},
  yticklabel style={font=\footnotesize},
  xticklabel style={font=\fontsize{6.5}{7.4}\selectfont,align=center,inner sep=1.5pt},
  tick style={black!45},major tick length=2pt,
  grid=major,grid style={black!12,thin},
  xlabel={Short Avg. (\%)},ylabel={Prefix error},
  label style={font=\footnotesize},
  xlabel style={at={(axis description cs:0.5,-0.185)},anchor=north},
  ylabel style={at={(axis description cs:-0.088,0.5)},anchor=south},
  clip=false,
  every axis plot/.append style={line width=0.9pt},
  ]
  \addplot[chWorst,mark=*,mark size=2.0pt]
    coordinates {(76.8,0.621) (79.5,0.528) (81.9,0.476) (83.7,0.447) (85.0,0.424)};
  \addplot[chFour,mark=square*,mark size=1.8pt,dash pattern=on 4pt off 1.5pt]
    coordinates {(76.8,0.369) (79.5,0.319) (81.9,0.291) (83.7,0.272) (85.0,0.254)};
  \addplot[chTwo,mark=triangle*,mark size=2.4pt]
    coordinates {(76.8,0.218) (79.5,0.198) (81.9,0.180) (83.7,0.167) (85.0,0.158)};
  \addplot[only marks,chOther,mark=diamond*,mark size=1.93pt,
    mark options={fill=white,draw=chOther,line width=0.70pt}]
    coordinates {(77.6,0.574) (77.4,0.589) (80.0,0.501) (78.5,0.552)
                 (80.3,0.505) (77.1,0.541) (82.1,0.468) (78.2,0.520)};
  \node[anchor=west,font=\footnotesize\bfseries,text=chWorst] at (axis cs:85.11,0.424) {WPDE};
  \node[anchor=west,font=\footnotesize\bfseries,text=chFour] at (axis cs:85.11,0.254) {PDE(4)};
  \node[anchor=west,font=\footnotesize\bfseries,text=chTwo] at (axis cs:85.11,0.158) {PDE(2)};
  \node[font=\footnotesize,anchor=east,fill=white,inner sep=2pt,text=chWorst]
    at (axis cs:85.15,0.625) {Spearman \(\rho\approx-0.94\) for WPDE};
\end{axis}
\end{tikzpicture}
\caption{Prefix errors on 500 held-out chunks. Lines show five objectives. Diamonds mark WPDE for eight controls.}
\label{fig:prefix_diagnostics}
\Description{The three error measures decrease from BC to CHASE as short-horizon success increases. Diamonds show the worst-prefix error of each additional control.}
\end{figure}

Figure~\ref{fig:prefix_diagnostics} shows that PDE(2), PDE(4), and
WPDE decrease along the five main objectives. From BC to
\textsc{CHASE}, WPDE falls from 0.621 to 0.424.
Across the 13 objectives, lower WPDE tracks higher Short Avg.
(Spearman \(\rho\approx-0.94\)). All variants share a backbone,
and \textsc{CHASE} trains on related errors. This association does
not establish causality or validate WPDE across architectures,
unrelated objectives, or distribution shifts.

\begin{table*}[t]
\centering
\small
\setlength{\tabcolsep}{3pt}
\renewcommand{\arraystretch}{1.06}
\begin{tabular*}{\textwidth}
{@{\extracolsep{\fill}}llccccc@{}}
\toprule
& & LIBERO-Plus Long
& \multicolumn{4}{c}{RoboCasa} \\
\cmidrule(lr){3-3}
\cmidrule(l){4-7}

Component
& Variant
& Short Avg. $\uparrow$
& Success $\uparrow$
& Trans. PDE $\downarrow$
& Rot. PDE $\downarrow$
& Timing $\downarrow$ \\
\midrule

Full model
& \textsc{CHASE}
& $\mathbf{85.0\pm1.6}$
& \textbf{50.2}
& \textbf{0.254}
& \textbf{0.091}
& \textbf{1.01} \\
\midrule

\multirow{6}{*}{Group weighting}
& Uniform (\textsc{CHASE}-U)
& $83.7\pm1.7$
& 44.7 & 0.286 & 0.119 & 1.41 \\

& Fixed tuned weights
& --- & 46.0 & 0.274 & 0.109 & 1.28 \\

& Whole-prefix activity
& 84.1 & 46.2 & 0.260 & 0.108 & 1.20 \\

& Raw local magnitude
& --- & 46.7 & 0.262 & 0.102 & 1.17 \\

& Shuffled local window
& 83.9 & 45.3 & 0.279 & 0.113 & 1.32 \\

& No recency ($\gamma=1$)
& 84.6 & 47.4 & --- & 0.096 & 1.08 \\
\midrule

Pose composition
& Tangent-space sum
& 84.7 & 47.8 & --- & 0.097 & 1.06 \\
\midrule

\multirow{2}{*}{Calibration}
& No uniform floor ($\alpha=1$)
& 84.4 & 46.8 & --- & 0.100 & 1.15 \\

& No metric clipping
& 83.8 & 45.9 & --- & 0.108 & 1.21 \\
\midrule

\multirow{2}{*}{Gripper feature}
& Endpoint only
& 84.7 & 46.9 & --- & 0.092 & 1.19 \\

& Occupancy only
& --- & 47.3 & --- & --- & 1.12 \\
\bottomrule
\end{tabular*}
\caption{
Component ablations with QwenOFT on LIBERO-Plus Long
and RoboCasa. Each variant changes one component of
full \textsc{CHASE}. The default model uses locally
calibrated reference weights, composed $SE(3)$ poses,
and both gripper features. Success rates are percentages,
with across-seed SD where available. Timing denotes
gripper transition error in steps. Dashes indicate
unreported results.
}
\label{tab:weighting_comparison}
\label{tab:mechanism_ablation}
\label{tab:gripper_features}
\end{table*}

\subsection{Objective and Design Ablations}
\label{sec:objective_ablation}

\paragraph{Prefix supervision.}
Supervising only the final prefix yields 78.5\% on Short Avg.
Averaging over all candidate horizons gives 79.5\%, and replacing
the mean with a soft maximum raises success to 81.9\%.
Using composed pose and gripper discrepancies with uniform weights
gives 83.7\%. Activity weighting brings success to 85.0\%.

\paragraph{Alternative losses.}
For clean normalized predictions \(a_i\), we penalize the mean
squared first difference \(\operatorname{mean}_i\|\Delta a_i\|^2\)
or second difference \(\operatorname{mean}_i\|\Delta^2 a_i\|^2\).
These controls reach 77.6\% and 77.4\%, respectively, compared
with 76.8\% for BC. Controller-space soft-DTW~\citep{cuturi2017soft}
aligns the two command sequences without composing pose increments
or scoring every candidate prefix. It reaches 80.0\%. Neither
smoothing nor sequence alignment matches the 85.0\% achieved by
\textsc{CHASE}.

The diagonal-matched control weights each native step loss
\(\ell_i\) by \(b_i\) from Section~\ref{sec:interpretation_complexity}.
It achieves 77.1\% on Short Avg. Fixed-scale risk retains composition and energy
normalization with uniform group weights and scales of
\(0.01\,\mathrm{m}\), \(0.1\,\mathrm{rad}\), and 1 for translation,
rotation, and gripper commands. Fixed-scale risk reaches 82.1\% and trails
\textsc{CHASE} by 2.9 points. Supervising only \(k=4\) (80.3\%)
or removing energy normalization (78.2\%) also lowers Short Avg.

\begin{table}[t]
\centering
\small
\setlength{\tabcolsep}{3pt}
\renewcommand{\arraystretch}{1.08}
\begin{tabular*}{\linewidth}
{@{\extracolsep{\fill}}lccc@{}}
\toprule
& \multicolumn{2}{c}{Gradient variation}
& LIBERO-Plus \\
\cmidrule(lr){2-3}
\cmidrule(l){4-4}
Objective
& CV $\downarrow$
& Max/Min $\downarrow$
& Avg. $\uparrow$ \\
\midrule
Diffusion Policy
& --- & --- & 73.9 \\

$+$ \textsc{CHASE}
& 0.48 & 2.90 & \textbf{76.5} \\

$+$ \textsc{CHASE} (Jacobian-norm.)
& \textbf{0.16}
& \textbf{1.42}
& 75.8 \\
\bottomrule
\end{tabular*}
\caption{
Jacobian normalization for Diffusion Policy.
CV and Max/Min measure auxiliary-gradient variation
across generative-time bins. Avg. reports mean
LIBERO-Plus success (\%). The native policy has
no auxiliary gradient.
}
\label{tab:jacobian_ablation}
\end{table}

\paragraph{Diffusion Policy.}
Normalizing for the reconstruction Jacobian reduces the coefficient
of variation of auxiliary gradients across generative-time bins
from 0.48 to 0.16. The ratio of the largest to the smallest gradient
falls from 2.90 to 1.42.
Mean LIBERO-Plus success remains above the baseline (75.8\% vs.\
73.9\%) but below default \textsc{CHASE} (76.5\%). The gains thus
persist with reduced gradient variation, although residual time
dependence may remain.

\subsection{Reference Weighting and Feature Ablations}
\label{sec:stage_weighting}

For \textbf{RQ4}, we hold the prefix discrepancy fixed and vary how
we weight translation, rotation, and gripper commands.
Locally aligned, calibrated weights give the highest observed
RoboCasa success and the lowest errors on all three measures
(Table~\ref{tab:weighting_comparison}). Success reaches 50.2\%,
exceeding uniform weights by 5.5 points, tuned fixed weights by
4.2 points, and raw local magnitudes by 3.5 points.

\paragraph{Temporal alignment.}
Whole-prefix weighting comes close on translation error (0.260
vs.\ 0.254) but yields larger rotation and timing errors.
Shuffling the local windows preserves a similar weight distribution
yet lowers success by 4.9 points. The Long results follow the same
pattern. The default window reaches 85.0\%, compared with 84.1\%
for whole-prefix activity, 84.6\% without recency weighting, and
83.9\% with shuffled windows. These point estimates favor matching
the reference window to the candidate execution horizon.

\paragraph{Pose and gripper features.}
Replacing the independent sum of tangent-space increments with
\(SE(3)\) composition adds only 0.3 points on Long and 2.4 points on
RoboCasa. Removing either the uniform floor or metric clipping
reduces success on both benchmarks. Combining gripper endpoint and
occupancy reduces timing error to 1.01 steps, compared with 1.19
for endpoint alone and 1.12 for occupancy alone. RoboCasa success rises
from 46.9\% or 47.3\% with one feature to 50.2\% with both.

\subsection{Real-Robot Evaluation}
\label{sec:real_robot}

\begin{figure}[t]
\centering
\includegraphics[width=\linewidth]{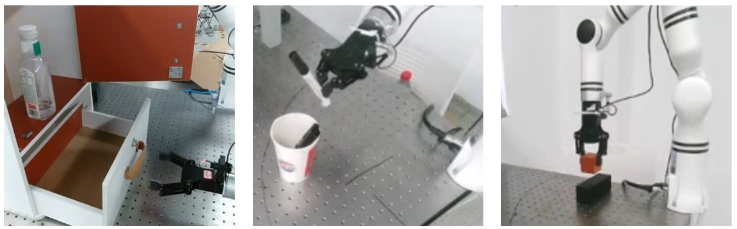}
\caption{From left to right, Open Door tests articulated motion, Transport Pen requires insertion into a holder, and Stack Cube requires precise alignment.}
\label{fig:real}
\Description{A robot opens a door, moves a pen into its holder, and places one cube on another.}
\end{figure}

\begin{table}[t]
\centering
\small
\setlength{\tabcolsep}{2pt}
\begin{tabular*}{\linewidth}{@{\extracolsep{\fill}}lcc@{}}
\toprule
Task & \(\pi_{0.5}\) & \(\pi_{0.5}+\textsc{CHASE}\) \\
\midrule
Open Door & 73.3 (22/30) & \textbf{83.3 (25/30)} \\
& \footnotesize [55.6, 85.8] & \footnotesize [66.4, 92.7] \\
\addlinespace[2pt]
Transport Pen & 63.3 (19/30) & \textbf{80.0 (24/30)} \\
& \footnotesize [45.5, 78.1] & \footnotesize [62.7, 90.5] \\
\addlinespace[2pt]
Stack Cube & 80.0 (24/30) & \textbf{90.0 (27/30)} \\
& \footnotesize [62.7, 90.5] & \footnotesize [74.4, 96.5] \\
\midrule
Overall & 72.2 (65/90) & \textbf{84.4 (76/90)} \\
\bottomrule
\end{tabular*}
\caption{Real-robot success (\%) with counts in parentheses.
Brackets give 95\% Wilson intervals for each task, conditional on
the trained policies.}
\label{tab:real_robot}
\end{table}

For \textbf{RQ5}, we compare \(\pi_{0.5}\)~\citep{intelligence2025pi05visionlanguageactionmodelopenworld}
with \(\pi_{0.5}+\textsc{CHASE}\) on the three tasks in
Figure~\ref{fig:real}. We train one policy per method from the same
pretrained checkpoint using 100 demonstrations per task, the same
training schedule, and the same action horizon. The only change is
to add \(\mathcal L_{\mathrm{CHASE}}\) to the training loss using the
continuous action expert's differentiable clean-action estimate.

\paragraph{Trial protocol.}
Both policies use the same cameras, controller frequency, and
deployment wrapper. We interleave 30 trials per task and method
to limit drift in lighting, calibration, and hardware conditions.
We randomize object positions and initial robot configurations
within the same ranges. Each trial runs without intervention for
up to 20 seconds and ends early on success or unsafe conditions.
Success requires the door to stay open, the pen to remain in its
holder, or the stacked cube to stay in place after the robot
disengages.

\paragraph{Outcomes.}
\textsc{CHASE} improves success on all three tasks
(Table~\ref{tab:real_robot}), with 11 additional successes in
90 trials (72.2\% to 84.4\%, a gain of 12.2 points).
Open Door and Stack Cube each gain 10.0 points.
Transport Pen shows the largest gain, from 63.3\% to 80.0\%,
but still fails in 6 of 30 trials. The Wilson intervals~\citep{wilson1927probable}
describe trial uncertainty for these policies. With one trained policy per method, we cannot assess variation across training seeds. We recorded misalignment, grasp
or gripper timing errors, collisions or unsafe contact, drops, and
timeouts qualitatively. The aggregate counts do not support a paired
significance test or a comparison of failure frequencies by type.

\section{Conclusion and Limitations}
\label{sec:conclusion}

We presented \textsc{CHASE}, a training-only objective that supervises controller-space pose and gripper discrepancies across candidate execution horizons. It adapts command-group
weights using local demonstrated activity without requiring stage annotations or modifying inference.
Across four policy families, \textsc{CHASE} consistently improves closed-loop success. It increases short-cadence success by 8.2 percentage points on the controlled Long suite, with 6.9 points achieved through uniform weighting, and improves real-robot success by 12.2 points. These results support prefix supervision as an effective training strategy for variable replanning horizons.

\textbf{Limitations:}
\textsc{CHASE} measures controller-space command discrepancies. Lower prefix errors do not guarantee more accurate physical trajectories, as contact dynamics, slip, actuator saturation, and feedback corrections remain unmodeled. Our evaluation is limited to incremental Cartesian pose commands with continuous gripper control.
For generative policies, Jacobian normalization reduces auxiliary-gradient variation but may leave residual time dependence.

\clearpage
\bibliographystyle{ACM-Reference-Format}
\bibliography{references}

\end{document}